\pdfoutput=1
\documentclass[10pt,twocolumn,letterpaper]{article}
\usepackage[letterpaper,top=0.58in,bottom=0.58in,left=0.62in,right=0.62in,columnsep=0.22in,headheight=13pt]{geometry}
\usepackage{lmodern}
\usepackage{amsmath, amssymb}
\usepackage{graphicx}
\usepackage{booktabs}
\usepackage{multirow}
\usepackage[numbers,sort&compress]{natbib}
\usepackage{xcolor}
\usepackage[hidelinks]{hyperref}
\hypersetup{
  pdftitle={Discrete-Time Energy-Tank Gating for Variable-Stiffness and Variable-Inertia Admittance Control},
  pdfauthor={Zhiyi Cheng and Shun Cheng},
  pdfkeywords={Variable admittance control, discrete-time passivity, virtual energy tank, variable stiffness and inertia, sampled-data control, collaborative robotics}
}
\usepackage{microtype}
\usepackage{placeins}
\newtheorem{theorem}{Theorem}
\newtheorem{corollary}{Corollary}
\newtheorem{proposition}{Proposition}
\newenvironment{IEEEproof}{\noindent\textbf{Proof.}\ }{\hfill$\square$\par\medskip}
\newenvironment{IEEEkeywords}{\noindent\textbf{\textit{Index Terms---}}}{\par\medskip}
\newcommand{\IEEEPARstart}[2]{\textbf{#1}#2}
\newcommand{\IEEEmembership}[1]{}
\newcommand\blfootnote[1]{\begingroup\renewcommand\thefootnote{}\footnote{#1}\addtocounter{footnote}{-1}\endgroup}
\date{}
\title{Discrete-Time Energy-Tank Gating for Variable-Stiffness and Variable-Inertia Admittance Control}

\author{Zhiyi Cheng$^{1}$ and Shun Cheng$^{2,*}$
}

\begin{document}
\maketitle
\blfootnote{$^{1}$Zhiyi Cheng is with the School of Intelligent Manufacturing, Guangzhou University of Applied Sciences, No. 20 Fengle Road, Lianhua Town, Dinghu District, Zhaoqing 526072, Guangdong, China (e-mail: chengzhiyi@gzasc.edu.cn).}
\blfootnote{$^{2}$Shun Cheng (corresponding author) is with the School of Computer Science and Software Engineering, Zhaoqing University, No. 55 Zhaoqing Avenue, Duanzhou District, Zhaoqing 526061, Guangdong, China (e-mail: chengshun@zqu.edu.cn). Source code, reproducible benchmark scripts, and an interactive MuJoCo demo are publicly available at \url{https://huggingface.co/spaces/shun1968/cobot-admittance-embodied}.}

\begin{abstract}
Variable admittance control adjusts collaborative-robot compliance across free motion, contact, and hand-guiding, yet concurrent modulation of virtual stiffness $K_d(t)$ and inertia $M_d(t)$ with fixed-step execution introduces both parameter-variation power and numerical discretization energy. Building on continuous-time variable-admittance energy tanks and semi-implicit Euler (SIE) implementations, we derive an exact finite-$\Delta t$ discrete energy ledger for explicit-damping SIE admittance control with diagonal parameters. Stage~(i) gates joint $K+M$ updates using only the pre-flow tank budget, paired with a post-projection convex-rescaling guard ($\gamma_k$) that enforces the realized budget in exact arithmetic, with an explicit float64 tolerance ($10^{-15}\text{ J}$) and rejection backstop. Stage~(ii) harvests a fraction $\beta$ of the derived effective-damping matrix $B_{\mathrm{eff},k+1}$, retaining an explicit nonnegative residual $R_k$ without asymptotic $\mathcal{O}(\Delta t^2)$ approximations. The condition $B_{\mathrm{eff},k+1}\succ 0$ defines a per-axis passivity-certificate boundary; safety clamps operate outside the guaranteed pre-clamp internal port $(\mathbf{F}_{\mathrm{eff},k}\mapsto\tilde{\mathbf{v}}_{k+1})$. In MuJoCo benchmarks evaluated at every tick, a stiffness-only tank ablation violates passivity by $0.0396\text{ J}$ under joint $K+M$ modulation, whereas our controller reports $0.0000\text{ J}$ at displayed precision and preserves $51.2\text{ mm}$ RMS deflection versus $21.8\text{ mm}$ for a high-damping comparison. Dedicated branch tests verify $\gamma_k$, pre-flow, clamp, and rejection paths. A sampling-period sweep brackets the $15.38\text{ ms}$ certificate boundary, and 10-seed delay tests ($0\text{--}6\text{ ms}$) confirm bounded outer-loop behavior. Guarantees apply only to the virtual internal port, not full robot dynamics or human safety.
\end{abstract}


\section{Introduction}

\IEEEPARstart{C}{ompliant} interaction controllers based on impedance and admittance dynamics~\cite{hogan1985impedance,siciliano1999robot} are essential whenever collaborative robots (cobots) share physical workspaces with humans and unstructured environments~\cite{haddadin2016phri,villani2018survey}. Modern multi-mode manipulation tasks—including those directed by high-level task planners—require switching seamlessly among distinct mechanical regimes: stiff free-space transit, soft low-impact contact, damped pushing, and zero-stiffness hand-guiding. Achieving smooth and responsive transitions across these regimes motivates \emph{variable admittance control}, where virtual stiffness $K_d(t)$, damping $B_d(t)$, and inertia $M_d(t)$ are modulated online.

However, online parameter modulation can compromise passivity. Differentiating mechanical storage reveals power terms $\frac{1}{2}\mathbf{e}^\top\dot{K}_d\mathbf{e}$ and $\frac{1}{2}\dot{\mathbf{e}}^\top\dot{M}_d\dot{\mathbf{e}}$ that can inject energy when stiffness increases under nonzero deflection or inertia increases at nonzero velocity~\cite{kronander2016stability}. Prior energy-tank frameworks restore passivity in continuous time by storing dissipated energy to fund variable stiffness~\cite{ferraguti2013tank}, joint variable inertia/stiffness/damping~\cite{ferraguti2015energy}, or variable-inertia updates bounded by available tank energy $T(t_i)-\delta$~\cite{talignani2017admittance}; recent variable admittance controllers also adopt semi-implicit Euler (Euler--Cromer) integration at fixed rate~\cite{sanchezvaldes2026smooth}. Deploying such schemes inside fixed-step digital controllers nonetheless leaves \emph{four practical engineering gaps}:
\begin{enumerate}
  \item \emph{Exact Discrete Accounting Under Joint $K+M$ Modulation:} While continuous-time tanks already handle variable inertia~\cite{ferraguti2015energy,talignani2017admittance}, finite-step implementations must account for the \emph{exact} realized parameter energy change after lower-bound projection—because clipping a negative component can make a candidate increment exceed the tank budget even when the unprojected net change is admissible.
  \item \emph{Continuous-to-Discrete Energy Leakage:} Proofs written in continuous time (or hybrid operator splitting with continuous intra-step flow) do not cover the actual discrete-time integrator running on a microcontroller. Harvesting continuous viscous dissipation $\mathbf{v}_k^\top B_k\mathbf{v}_k\Delta t$ ignores numerical energy generated by finite sampling period $\Delta t$.
  \item \emph{Lack of a Checkable Passivity-Certificate Boundary:} Many implementations rely on qualitative heuristics (e.g., ``$\Delta t$ is much smaller than the ramping time constant'') rather than an explicit, online-checkable algebraic passivity-certificate boundary for the chosen integrator.
  \item \emph{Blurred Port and Guarantee Scope:} High-level descriptions frequently conflate the guaranteed pre-clamp virtual admittance port with post-clamp outputs, inverse kinematics, sensor filtering, communication delay, or certified human-contact safety~\cite{iso15066}.
\end{enumerate}

\begin{figure*}[t]
  \centering
  \includegraphics[width=0.84\textwidth]{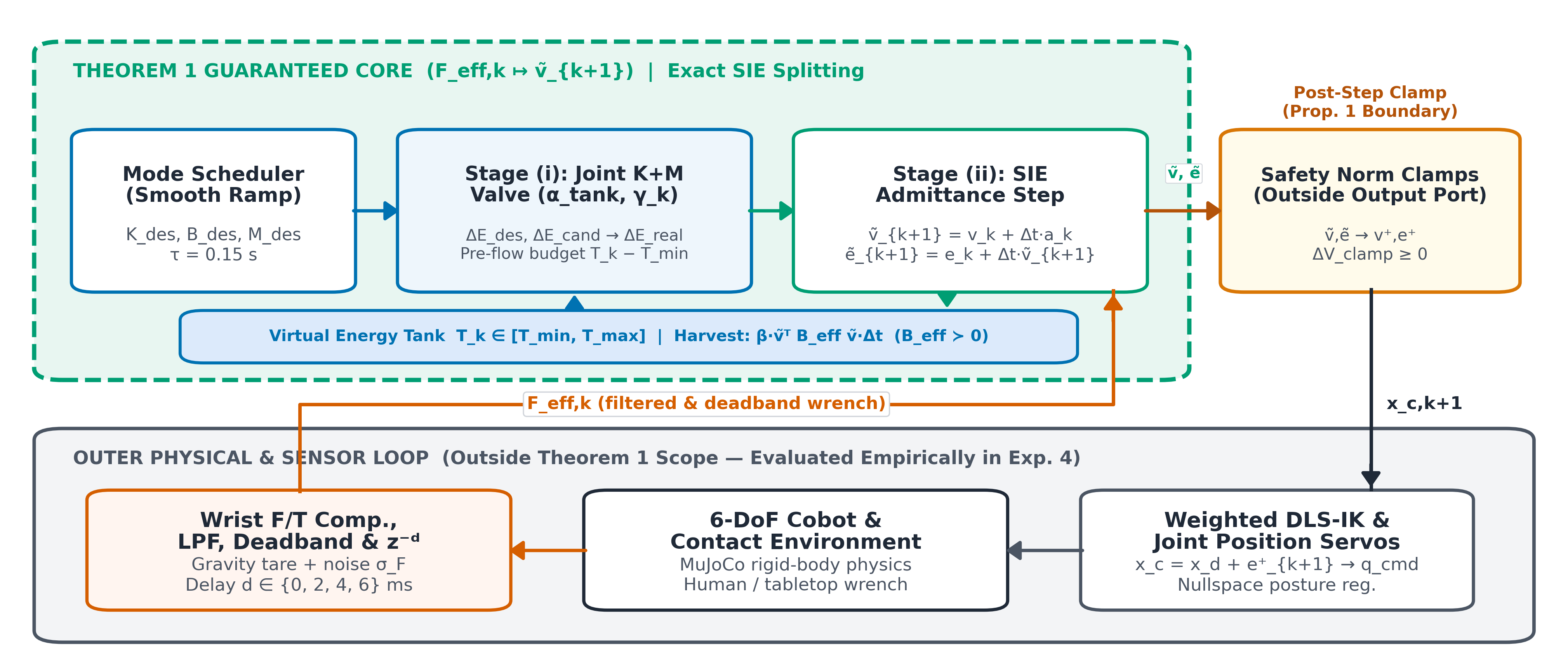}
  \caption{Discrete-time variable admittance architecture separating the \textbf{Theorem~\ref{thm:sie_passivity} guaranteed pre-clamp internal port} $(\mathbf{F}_{\mathrm{eff},k}\mapsto\tilde{\mathbf{v}}_{k+1})$ (dashed green box: smooth mode scheduler, Stage~(i) joint $K+M$ valve with $\alpha_{\mathrm{tank},k}$ and post-projection guard $\gamma_k$ using pre-flow budget $T_k-T_{\min}$, Stage~(ii) semi-implicit Euler dynamics with exact $B_{\mathrm{eff},k+1}$ harvesting from $\tilde{\mathbf{v}}_{k+1}$) from the \textbf{post-step safety norm clamps} (amber box, Proposition~\ref{prop:scope} boundary: $\tilde{\mathbf{v}},\tilde{\mathbf{e}}\to\mathbf{v}^+,\mathbf{e}^+$) and the \textbf{outer physical and sensor loop} (bottom gray box: DLS-IK, 6-DoF cobot contact physics, wrist F/T gravity compensation, LPF/deadband, and transport delay $z^{-d}$), evaluated empirically in Exp.~4.}
  \label{fig:block}
\end{figure*}

Rather than claiming the first passive variable-inertia tank or the use of semi-implicit Euler itself, this paper closes these four gaps with a tight, auditable discrete-time formulation (Fig.~\ref{fig:block}). Its primary contributions are:
\begin{itemize}
  \item \textbf{Exact Finite-$\Delta t$ SIE Energy Ledger:} For the explicit-damping semi-implicit Euler update, an exact algebraic completing-the-square ledger retaining its nonnegative residual $R_k$ yields the closed-form effective-damping matrix $B_{\mathrm{eff},k+1}$ and a per-axis passivity-certificate boundary $\Delta t<\Delta t_{\mathrm{crit}}$ (Corollary~\ref{cor:dt_bound}) without $\mathcal{O}(\Delta t^2)$ approximations.
  \item \textbf{Pre-Flow Joint $K+M$ Valve with Post-Projection Closure:} A two-stage update (Algorithm~1) combining a strictly pre-flow joint $K+M$ valve ($\alpha_{\mathrm{tank},k}$), a post-projection convex-rescaling guard ($\gamma_k$) with a floating-point rejection backstop, and an unambiguous separation between the guaranteed pre-clamp internal port $(\mathbf{F}_{\mathrm{eff},k}\mapsto\tilde{\mathbf{v}}_{k+1})$ and post-step safety clamps (Theorem~\ref{thm:sie_passivity}, Proposition~\ref{prop:scope}).
  \item \textbf{Ablations, Branch Tests, and Multi-Seed Validation:} MuJoCo evaluations comparing five controllers (including an adapted stiffness-only tank ablation), a sampling-period sweep bracketing the passivity-certificate boundary, $\beta$/$T_0$/excitation-grid sensitivity sweeps, 10-seed coupled 6-DoF delay tests ($0\text{--}6\text{ ms}$), CPU timing profiling, and four targeted tests activating the $\gamma_k$, pre-flow, clamp, and float64-rejection branches (Exp.~6).
\end{itemize}

\section{Related Work}

\subsection{Variable Compliance Control and Virtual Energy Tanks}
Foundational impedance and admittance control laws~\cite{hogan1985impedance,siciliano1999robot} allow cobots to trade position stiffness for contact compliance, typically implemented via damped least-squares inverse kinematics (DLS-IK) on position-controlled industrial arms~\cite{nakamura1986inverse,chiaverini1994review}. Kronander and Billard~\cite{kronander2016stability} derived state-independent damping lower bounds ensuring stability under variable stiffness and damping, yet such bounds are conservative in free space and hand-guiding—severely penalizing compliance responsiveness.

Ferraguti et al.~\cite{ferraguti2013tank} introduced virtual energy tanks for passive variable-stiffness impedance control, and subsequently extended the framework in~\cite{ferraguti2015energy} to passivate time-varying \emph{inertia, stiffness, and damping} in tank-based variable admittance control for robotic surgery. Talignani Landi et al.~\cite{talignani2017admittance} directly analyzed constant-damping, variable-inertia admittance control, bounding allowable inertia increases using the available tank energy $T(t_i)-\delta$. Subsequent extensions applied energy tanks to hierarchical variable impedance control of redundant manipulators~\cite{michel2022safety} and passive shared-autonomy architectures~\cite{benzi2022energy}, while Nini et al.~\cite{nini2025art} integrated energy tanks with ISO/TS~15066~\cite{iso15066} Power and Force Limiting (PFL) energy budgets. Most recently, Sánchez-Valdés et al.~\cite{sanchezvaldes2026smooth} implemented smooth variable admittance control with latching dynamics using semi-implicit Euler (Euler--Cromer) integration at $100\text{ Hz}$ with Lyapunov stability analysis. Our work does not claim priority for variable-inertia energy tanks, pre-flow budgeting, or SIE integration; instead, it derives the \emph{exact finite-$\Delta t$ discrete energy ledger} ($B_{\mathrm{eff},k+1}$ plus nonnegative residual $R_k$) for explicit-damping SIE updates and closes the \emph{post-projection parameter-budget gap} via convex rescaling ($\gamma_k$) and an explicit pre-clamp port definition.

\subsection{Sampled-Data and Discrete-Time Passivity}
In sampled-data haptics and robotics, Colgate and Schenkel~\cite{colgate1997passivity} established classic virtual-wall passivity limits relating virtual stiffness, damping, and sampling period $T_s$. Hannaford and Ryu~\cite{hannaford2002time} introduced Time-Domain Passivity Control (TDPC), monitoring discrete input-output energy via passivity observers/controllers, while Stramigioli et al.~\cite{stramigioli2005sampled} formalized discrete port-Hamiltonian energy conservation via sample-and-hold passive couplings. Our approach complements TDPC and discrete port-Hamiltonian control by deriving a closed-form \emph{semi-implicit Euler} effective damping matrix $B_{\mathrm{eff},k+1}$ directly tailored to variable-mass, variable-stiffness admittance dynamics, enabling proactive pre-step valve gating instead of reactive post-violation damping injection.

\section{Discrete-Time Variable Admittance and Energy-Tank Gating}

\subsection{Variable Admittance Dynamics and Two-Stage Operator Splitting}
Consider the 6-DoF Cartesian admittance offset $\mathbf{e}=\mathbf{x}_c-\mathbf{x}_d\in\mathbb{R}^6$ and velocity $\mathbf{v}=\dot{\mathbf{e}}\in\mathbb{R}^6$ driven by an effective external wrench $\mathbf{F}_{\mathrm{eff}}\in\mathbb{R}^6$:
\begin{equation}
  M_d(t)\ddot{\mathbf{e}} + B_d(t)\dot{\mathbf{e}} + K_d(t)\mathbf{e} = \mathbf{F}_{\mathrm{eff}},
  \label{eq:adm_cont}
\end{equation}
where $M_d=\mathrm{diag}(\mathbf{m})\succ 0$, $B_d=\mathrm{diag}(\mathbf{b})\succ 0$, and $K_d=\mathrm{diag}(\mathbf{k})\succeq 0$ are diagonal virtual inertia, damping, and stiffness matrices. Given a discrete sampling period $\Delta t>0$ and target mode parameters $(M_{\mathrm{tgt}},B_{\mathrm{tgt}},K_{\mathrm{tgt}})$, a first-order scheduler ($\tau>0$) proposes desired increments
\begin{equation}
  \Delta X_{\mathrm{des}} = \min\!\big(1,\tfrac{\Delta t}{\tau}\big)\big(X_{\mathrm{tgt}} - X_k\big),\; X\!\in\!\{K,B,M\}.
\end{equation}
The abrupt-switching baseline is implemented as the limiting case $\Delta X_{\mathrm{des}}=X_{\mathrm{tgt}}-X_k$, rather than by evaluating $\Delta t/\tau$ at $\tau=0$.

We augment the mechanical energy storage
\begin{equation}
  V_k = \tfrac{1}{2}\mathbf{v}_k^\top M_k\mathbf{v}_k + \tfrac{1}{2}\mathbf{e}_k^\top K_k\mathbf{e}_k
\end{equation}
with a scalar virtual energy tank $T_k\in[T_{\min},T_{\max}]$ ($0<T_{\min}<T_{\max}$) to form the augmented storage $W_k=V_k+T_k$. Each control tick executes two strictly ordered stages:

\emph{Stage~(i) — Joint $K+M$ Parameter Gating at Frozen $(\mathbf{e}_k,\mathbf{v}_k)$:} Compute the desired discrete parameter-variation energy change
\begin{equation}
  \Delta E_{\mathrm{var,des},k} = \tfrac{1}{2}\mathbf{e}_k^\top\Delta K_{\mathrm{des}}\,\mathbf{e}_k + \tfrac{1}{2}\mathbf{v}_k^\top\Delta M_{\mathrm{des}}\,\mathbf{v}_k.
  \label{eq:de_des}
\end{equation}
Using the \emph{strictly pre-flow} available tank budget $E_{\mathrm{avail},k}=\max(0,\,T_k-T_{\min})$ (never borrowing unharvested dissipation from Stage~(ii)), compute the scalar passivity valve
\begin{equation}
  \alpha_{\mathrm{tank},k} = \begin{cases}
    1, & \!\!\Delta E_{\mathrm{des},k} \le E_{\mathrm{avail},k}, \\[3pt]
    \mathrm{clip}\!\left(\dfrac{E_{\mathrm{avail},k}}{\Delta E_{\mathrm{des},k}},0,1\right), & \!\!\Delta E_{\mathrm{des},k} > E_{\mathrm{avail},k},
  \end{cases}
  \label{eq:valve}
\end{equation}
where $\Delta E_{\mathrm{des},k}\equiv\Delta E_{\mathrm{var,des},k}$.
Apply gated stiffness and inertia updates alongside unrestricted smooth damping (whose positive-definiteness is purely dissipative), forming the projected candidates
\begin{equation}
  \begin{aligned}
  K_{\mathrm{cand},k} &= \max\!\big(0,\,K_k+\alpha_{\mathrm{tank},k}\Delta K_{\mathrm{des}}\big), \\
  M_{\mathrm{cand},k} &= \max\!\big(m_{\mathrm{lb}},\,M_k+\alpha_{\mathrm{tank},k}\Delta M_{\mathrm{des}}\big), \\
  B_{k+1} &= \max\!\big(b_{\mathrm{lb}},\,B_k+\Delta B_{\mathrm{des}}\big),
  \end{aligned}
  \label{eq:param_upd}
\end{equation}
with positive safety floors $m_{\mathrm{lb}}=0.1$ and $b_{\mathrm{lb}}=0.5$. Because clipping a negative component can make a candidate energy change less negative or even positive, the net desired-energy valve alone does not enforce the budget when a lower bound activates. Let $\Delta E_{\mathrm{cand},k}=\frac{1}{2}\mathbf{e}_k^\top(K_{\mathrm{cand},k}-K_k)\mathbf{e}_k+\frac{1}{2}\mathbf{v}_k^\top(M_{\mathrm{cand},k}-M_k)\mathbf{v}_k$. To close this gap, a post-projection convex-rescaling guard sets
\begin{equation}
  \gamma_k = \begin{cases}
    1, & \Delta E_{\mathrm{cand},k} \le E_{\mathrm{avail},k}, \\[3pt]
    \mathrm{clip}\!\left(\dfrac{E_{\mathrm{avail},k}}{\Delta E_{\mathrm{cand},k}},0,1\right), & \Delta E_{\mathrm{cand},k} > E_{\mathrm{avail},k},
  \end{cases}
  \label{eq:post_proj_guard}
\end{equation}
and updates
\begin{equation}
  \begin{aligned}
  K_{k+1} &= K_k + \gamma_k\big(K_{\mathrm{cand},k}-K_k\big), \\
  M_{k+1} &= M_k + \gamma_k\big(M_{\mathrm{cand},k}-M_k\big).
  \end{aligned}
  \label{eq:param_accept}
\end{equation}
Because $(K_k,M_k)$ and $(K_{\mathrm{cand},k},M_{\mathrm{cand},k})$ are both feasible and $\gamma_k\in[0,1]$, convexity preserves $K_{k+1}\succeq 0$ and $M_{k+1}\succeq m_{\mathrm{lb}}I$ without a second projection. (In floating-point code, the guard triggers when $\Delta E_{\mathrm{cand},k}>E_{\mathrm{avail},k}+10^{-15}\text{ J}$, and rejects the gated update by setting $(K_{k+1},M_{k+1})=(K_k,M_k)$ if post-scaling rounding still yields $\Delta E_{\mathrm{real},k}>E_{\mathrm{avail},k}+10^{-15}\text{ J}$.) Let $\Delta E_{\mathrm{real},k}=\frac{1}{2}\mathbf{e}_k^\top(K_{k+1}-K_k)\mathbf{e}_k+\frac{1}{2}\mathbf{v}_k^\top(M_{k+1}-M_k)\mathbf{v}_k$ be the exact realized parameter energy change, and update the intermediate tank state:
\begin{equation}
  T_k^- = \mathrm{clip}\!\big(T_k - \max(0,\,\Delta E_{\mathrm{real},k}),\,T_{\min},\,T_{\max}\big).
  \label{eq:tank_mid}
\end{equation}
(Note that setting $\Delta E_{\mathrm{var,des},k}=\frac{1}{2}\mathbf{e}_k^\top\Delta K_{\mathrm{des}}\mathbf{e}_k$ and updating $M_{k+1}$ with $\alpha=1$ yields the stiffness-only tank ablation adapted from~\cite{ferraguti2013tank} for our benchmarks.)

\emph{Stage~(ii) — Semi-Implicit Euler Flow and Exact $B_{\mathrm{eff}}$ Harvesting:} Holding $(K_{k+1},B_{k+1},M_{k+1})$ constant, integrate~\eqref{eq:adm_cont} via semi-implicit Euler to obtain the \emph{pre-clamp internal state} $(\tilde{\mathbf{v}}_{k+1},\tilde{\mathbf{e}}_{k+1})$:
\begin{align}
  \mathbf{a}_k &= M_{k+1}^{-1}\big(\mathbf{F}_{\mathrm{eff},k}-B_{k+1}\mathbf{v}_k-K_{k+1}\mathbf{e}_k\big), \label{eq:sie_a}\\
  \tilde{\mathbf{v}}_{k+1} &= \mathbf{v}_k + \Delta t\,\mathbf{a}_k, \qquad \tilde{\mathbf{e}}_{k+1} = \mathbf{e}_k + \Delta t\,\tilde{\mathbf{v}}_{k+1}. \label{eq:sie_ve}
\end{align}
Define the \emph{exact effective discrete damping matrix}
\begin{equation}
  B_{\mathrm{eff},k+1} = B_{k+1} - \frac{\Delta t}{2}\Big(K_{k+1} + B_{k+1}M_{k+1}^{-1}B_{k+1}\Big),
  \label{eq:beff}
\end{equation}
harvest a fraction $\beta\in[0,1)$ (here $\beta=0.85$) of the clamped non-negative effective-damping term $P_{\mathrm{diss,SIE},k}=\tilde{\mathbf{v}}_{k+1}^\top\max(0,B_{\mathrm{eff},k+1})\tilde{\mathbf{v}}_{k+1}$ into the tank (elementwise $\max$ for diagonal matrices):
\begin{equation}
  T_{k+1} = \min\!\big(T_{\max},\, T_k^- + \beta P_{\mathrm{diss,SIE},k}\Delta t\big),
  \label{eq:tank_end}
\end{equation}
audit the internal port supply $\Delta t\,\tilde{\mathbf{v}}_{k+1}^\top\mathbf{F}_{\mathrm{eff},k}$ using the \emph{pre-clamp} velocity $\tilde{\mathbf{v}}_{k+1}$, and only then apply optional post-step radial velocity/offset safety clamps producing stored states $(\mathbf{v}_{k+1}^+,\mathbf{e}_{k+1}^+)$ and command $\mathbf{x}_{c,k+1}=\mathbf{x}_{d,k+1}+\mathbf{e}_{k+1}^+$ (Algorithm~1).

\begin{figure}[t]
\centering
\begingroup
\footnotesize
\setlength{\tabcolsep}{3.5pt}
\begin{tabular}{@{}lp{0.88\columnwidth}@{}}
\toprule
\multicolumn{2}{@{}l}{\textbf{Algorithm 1:} Per-Tick Execution Order (Pre-Clamp Port)} \\
\midrule
1: & Filter wrench (LPF) and apply radial deadband $\to \mathbf{F}_{\mathrm{eff},k}$. \\
2: & \textbf{Stage~(i)} (frozen $\mathbf{e}_k,\mathbf{v}_k$): compute $E_{\mathrm{avail},k}=\max(0,T_k-T_{\min})$, $\Delta E_{\mathrm{des},k}$~\eqref{eq:de_des}, $\alpha_{\mathrm{tank},k}$~\eqref{eq:valve}, and projected candidates $(K_{\mathrm{cand},k},M_{\mathrm{cand},k},B_{k+1})$~\eqref{eq:param_upd}. \\
3: & Recompute $\Delta E_{\mathrm{cand},k}$; apply convex-rescaling $\gamma_k$~\eqref{eq:post_proj_guard}--\eqref{eq:param_accept} (reject to $(K_k,M_k)$ if float64 rounding yields $\Delta E_{\mathrm{real},k}>E_{\mathrm{avail},k}+10^{-15}\text{ J}$); update $T_k^-$~\eqref{eq:tank_mid}. \\
4: & \textbf{Stage~(ii)}: compute unconstrained SIE $(\tilde{\mathbf{v}}_{k+1},\tilde{\mathbf{e}}_{k+1})$~\eqref{eq:sie_a}--\eqref{eq:sie_ve} and pre-clamp storage $\tilde{V}_{k+1}$. \\
5: & Harvest $\beta\tilde{\mathbf{v}}_{k+1}^\top\max(0,B_{\mathrm{eff},k+1})\tilde{\mathbf{v}}_{k+1}\Delta t$ into $T_{k+1}$~\eqref{eq:tank_end}. \\
6: & Audit internal port supply $\Delta t\,\tilde{\mathbf{v}}_{k+1}^\top\mathbf{F}_{\mathrm{eff},k}$ (Theorem~\ref{thm:sie_passivity}). \\
7: & \textbf{Post-step clamps} (outside port): radial velocity/offset clamp $(\tilde{\mathbf{v}}_{k+1},\tilde{\mathbf{e}}_{k+1})\!\to\!(\mathbf{v}_{k+1}^+,\mathbf{e}_{k+1}^+)$; set next state $(\mathbf{v}_{k+1},\mathbf{e}_{k+1})\!\leftarrow\!(\mathbf{v}_{k+1}^+,\mathbf{e}_{k+1}^+)$; output $\mathbf{x}_{c,k+1}=\mathbf{x}_{d,k+1}+\mathbf{e}_{k+1}^+$. \\
\bottomrule
\end{tabular}
\endgroup
\end{figure}

\subsection{Exact Discrete-Time Passivity Analysis}

\begin{theorem}[Conditional Discrete-Time Passivity]\label{thm:sie_passivity}
Assume $T_0\in[T_{\min},T_{\max}]$ ($T_{\min}>0$), $\beta\in[0,1)$, and feasible diagonal matrices $K_0\succeq 0$, $M_0\succeq m_{\mathrm{lb}}I$, and $B_{k+1}\succ 0$. Under the Stage~(i) update~\eqref{eq:de_des}--\eqref{eq:tank_mid} (which enforces $\Delta E_{\mathrm{real},k}\le E_{\mathrm{avail},k}$ for every accepted update with $\Delta E_{\mathrm{real},k}>0$, even when lower-bound projection activates), if $\Delta t$ satisfies $B_{\mathrm{eff},k+1}\succeq 0$ for all $k\ge 0$, then in exact arithmetic the update~\eqref{eq:de_des}--\eqref{eq:tank_end} preserves $K_k\succeq 0$, $M_k\succeq m_{\mathrm{lb}}I$, and $T_k\in[T_{\min},T_{\max}]$ for all $k$, and satisfies the finite-$\Delta t$ inequality for the \emph{pre-clamp} internal state $(\tilde{\mathbf{v}}_{k+1},\tilde{\mathbf{e}}_{k+1})$ with $\tilde{W}_{k+1}=\tilde{V}_{k+1}+T_{k+1}$:
\begin{equation}
  \begin{aligned}
  \tilde{W}_{k+1}-W_k &\le \Delta t\,\tilde{\mathbf{v}}_{k+1}^\top\mathbf{F}_{\mathrm{eff},k} \\
  &\quad - (1-\beta)\Delta t\,\tilde{\mathbf{v}}_{k+1}^\top B_{\mathrm{eff},k+1}\tilde{\mathbf{v}}_{k+1}.
  \end{aligned}
  \label{eq:thm_exact}
\end{equation}
Consequently, the discrete \emph{pre-clamp internal port} $(\mathbf{F}_{\mathrm{eff},k}\mapsto\tilde{\mathbf{v}}_{k+1})$ is passive with respect to $W$ under the stated conditions (and, by Proposition~\ref{prop:scope}, post-step clamps only lower the carried-over storage $W_{k+1}\le\tilde{W}_{k+1}$):
\begin{equation}
  W_N - W_0 \le \sum_{k=0}^{N-1}\Delta t\,\tilde{\mathbf{v}}_{k+1}^\top\mathbf{F}_{\mathrm{eff},k}, \qquad \forall N\ge 1.
  \label{eq:thm_sum}
\end{equation}
\end{theorem}

\begin{IEEEproof}
Let $V_k^+=\frac{1}{2}\mathbf{v}_k^\top M_{k+1}\mathbf{v}_k+\frac{1}{2}\mathbf{e}_k^\top K_{k+1}\mathbf{e}_k$ denote the post-Stage~(i) mechanical energy. We bound the two stages separately.

\emph{Stage~(i):} Assume inductively that $K_k\succeq 0$, $M_k\succeq m_{\mathrm{lb}}I$, and $T_k\in[T_{\min},T_{\max}]$. By~\eqref{eq:param_upd}, $K_{\mathrm{cand},k}\succeq 0$ and $M_{\mathrm{cand},k}\succeq m_{\mathrm{lb}}I$. If $\Delta E_{\mathrm{cand},k}\le E_{\mathrm{avail},k}$, then $\gamma_k=1$, the candidate is accepted directly, and $\Delta E_{\mathrm{real},k}=\Delta E_{\mathrm{cand},k}\le E_{\mathrm{avail},k}$. If $\Delta E_{\mathrm{cand},k}>E_{\mathrm{avail},k}$, then~\eqref{eq:post_proj_guard}--\eqref{eq:param_accept} form a convex combination of $(K_k,M_k)$ and $(K_{\mathrm{cand},k},M_{\mathrm{cand},k})$ with $\gamma_k\in[0,1]$, preserving $K_{k+1}\succeq 0$ and $M_{k+1}\succeq m_{\mathrm{lb}}I$ without a second projection, and yielding $\Delta E_{\mathrm{real},k}=\gamma_k\Delta E_{\mathrm{cand},k}=E_{\mathrm{avail},k}$ in exact arithmetic (or $0\le E_{\mathrm{avail},k}$ if the update is rejected). Thus, in all cases, either $\Delta E_{\mathrm{real},k}\le 0$ (so $T_k^-=T_k$ and $(V_k^++T_k^-)-(V_k+T_k)=\Delta E_{\mathrm{real},k}\le 0$) or $0<\Delta E_{\mathrm{real},k}\le E_{\mathrm{avail},k}=T_k-T_{\min}$ (so the lower clip in~\eqref{eq:tank_mid} is inactive, $T_k^-=T_k-\Delta E_{\mathrm{real},k}\in[T_{\min},T_{\max}]$, and $(V_k^++T_k^-)-(V_k+T_k)=0$). Hence $T_k^-\in[T_{\min},T_{\max}]$ and $V_k^++T_k^-\le V_k+T_k$.

\emph{Stage~(ii):} Dropping the $k+1$ subscript on constant $(M,B,K)$ and writing $(\tilde{\mathbf{v}},\tilde{\mathbf{e}})$ for $(\tilde{\mathbf{v}}_{k+1},\tilde{\mathbf{e}}_{k+1})$, use
$\frac{1}{2}(\mathbf{a}^\top S\mathbf{a}-\mathbf{b}^\top S\mathbf{b})=(\mathbf{a}-\mathbf{b})^\top S\mathbf{a}-\frac{1}{2}(\mathbf{a}-\mathbf{b})^\top S(\mathbf{a}-\mathbf{b})$ for symmetric $S$. The update~\eqref{eq:sie_ve} gives
\begin{align*}
  &\tfrac{1}{2}\big(\tilde{\mathbf{v}}^\top M\tilde{\mathbf{v}}-\mathbf{v}_k^\top M\mathbf{v}_k\big)\\
  &\quad= \Delta t\,\tilde{\mathbf{v}}^\top M\mathbf{a}_k
  -\tfrac{\Delta t^2}{2}\mathbf{a}_k^\top M\mathbf{a}_k,\\
  &\tfrac{1}{2}\big(\tilde{\mathbf{e}}^\top K\tilde{\mathbf{e}}-\mathbf{e}_k^\top K\mathbf{e}_k\big)\\
  &\quad= \Delta t\,\tilde{\mathbf{v}}^\top K\mathbf{e}_k
  +\tfrac{\Delta t^2}{2}\tilde{\mathbf{v}}^\top K\tilde{\mathbf{v}}.
\end{align*}
Substituting $M\mathbf{a}_k=\mathbf{F}_{\mathrm{eff},k}-B\mathbf{v}_k-K\mathbf{e}_k$ and $\mathbf{v}_k=\tilde{\mathbf{v}}-\Delta t\,\mathbf{a}_k$, and cancelling the common stiffness term, yields
\begin{align*}
  \tilde{V}_{k+1}-V_k^+ &= \Delta t\,\tilde{\mathbf{v}}^\top\mathbf{F}_{\mathrm{eff},k}
  -\Delta t\,\tilde{\mathbf{v}}^\top B\tilde{\mathbf{v}}\\
  &\quad +\tfrac{\Delta t^2}{2}\tilde{\mathbf{v}}^\top K\tilde{\mathbf{v}}
  +\Delta t^2\,\tilde{\mathbf{v}}^\top B\mathbf{a}_k\\
  &\quad -\tfrac{\Delta t^2}{2}\mathbf{a}_k^\top M\mathbf{a}_k.
\end{align*}
Completing the square gives the exact identity
\begin{align*}
  &\Delta t^2\,\tilde{\mathbf{v}}^\top B\mathbf{a}_k
  -\tfrac{\Delta t^2}{2}\mathbf{a}_k^\top M\mathbf{a}_k\\
  &\quad=-\tfrac{\Delta t^2}{2}\|\mathbf{a}_k-M^{-1}B\tilde{\mathbf{v}}\|_M^2
  +\tfrac{\Delta t^2}{2}\tilde{\mathbf{v}}^\top B M^{-1} B\tilde{\mathbf{v}}.
\end{align*}
Thus, with the nonnegative residual
$R_k=\frac{\Delta t^2}{2}\|\mathbf{a}_k-M_{k+1}^{-1}B_{k+1}\tilde{\mathbf{v}}_{k+1}\|_{M_{k+1}}^2\ge 0$,
the exact one-step balance is
\begin{equation*}
  \tilde{V}_{k+1}-V_k^+=\Delta t\,\tilde{\mathbf{v}}_{k+1}^\top\mathbf{F}_{\mathrm{eff},k}
  -\Delta t\,\tilde{\mathbf{v}}_{k+1}^\top B_{\mathrm{eff},k+1}\tilde{\mathbf{v}}_{k+1}-R_k,
\end{equation*}
which implies the dissipation inequality used by the tank. Since $B_{\mathrm{eff},k+1}\succeq 0$, the upper clip in~\eqref{eq:tank_end} only discards excess energy, so $T_{k+1}-T_k^-\le\beta\Delta t\,\tilde{\mathbf{v}}_{k+1}^\top B_{\mathrm{eff},k+1}\tilde{\mathbf{v}}_{k+1}$ and $T_{k+1}\in[T_{\min},T_{\max}]$. Adding the two stage bounds proves~\eqref{eq:thm_exact}. Since post-step clamps yield $W_{k+1}\le\tilde{W}_{k+1}$ (Proposition~\ref{prop:scope}), summing over $k$ and using $\beta<1$ gives~\eqref{eq:thm_sum}.
\end{IEEEproof}

\begin{corollary}[Passivity-Certificate Boundary]\label{cor:dt_bound}
At step $k$, for diagonal admittance parameters $(m_{i,k+1},b_{i,k+1},k_{i,k+1})$ with $b_{i,k+1}>0$, the condition $B_{\mathrm{eff},k+1}\succ 0$ holds if and only if
\begin{equation}
  \Delta t < \Delta t_{\mathrm{crit},k+1} \triangleq \min_{i\in\{1,\dots,6\}} \frac{2\,b_{i,k+1}}{k_{i,k+1} + b_{i,k+1}^2/m_{i,k+1}}.
  \label{eq:dt_crit}
\end{equation}
Equivalently, $B_{\mathrm{eff},i}/b_i=1-\frac{\Delta t}{2}(k_i/b_i+b_i/m_i)$ on each axis. Here $\Delta t_{\mathrm{crit},k+1}$ is a \emph{passivity-certificate boundary} for the explicit-damping SIE operator, not an exact stability boundary of the full physical closed loop. A fixed sampling period must satisfy~\eqref{eq:dt_crit} at every step and on every axis, using consistent translational or rotational units. For example, $(m,b,k)=(1.5\text{ kg},110\text{ N}\cdot\text{s/m},360\text{ N/m})$ gives $\Delta t_{\mathrm{crit}}=26.1\text{ ms}$ and $B_{\mathrm{eff}}/b=0.923$ at $\Delta t=2\text{ ms}$. Across all nominal, non-stress mode tuples of the proposed controller in Table~\ref{tab:modes} (translational and rotational, excluding the Exp.~2 stress configuration), the minimum is $\Delta t_{\mathrm{crit}}=99.53\text{ ms}$ (S2/S3 soft mode), and across all axis-wise transition-box corners $[K_{\min},K_{\max}]\!\times\![B_{\min},B_{\max}]\!\times\![M_{\min},M_{\max}]$ of our controller in Exps.~1--5 (excluding Exp.~2 and the fixed $B=120$ comparison), the worst-case bound is $44.94\text{ ms}$ at $(m,b,k)=(2.0,80.0,360.0)$ in Exp.~5 (while the \texttt{high\_damping\_b120} transition box reaches $24.10\text{ ms}$ at $(1.5,120.0,360.0)$), all well above $\Delta t=2\text{ ms}$. If $B_{\mathrm{eff}}$ has a negative diagonal entry, clamping the harvested term avoids withdrawing energy on that basis, but Theorem~\ref{thm:sie_passivity} no longer applies.
\end{corollary}

\begin{proposition}[Clamps and Port Boundary]\label{prop:scope}
In Step~7 of Algorithm~1, radial velocity clamping ($\mathbf{v}^+=c\tilde{\mathbf{v}}$ with $c=v_{\max}/\|\tilde{\mathbf{v}}\|<1$) multiplies $\frac{1}{2}\tilde{\mathbf{v}}^\top M_{k+1}\tilde{\mathbf{v}}$ by $c^2$; radial offset clamping ($\mathbf{e}^+=c_e\tilde{\mathbf{e}}$ with $c_e=e_{\max}/\|\tilde{\mathbf{e}}\|<1$) multiplies each $\tilde{e}_i^2$ by $c_e^2$; and velocity zeroing on offset saturation does not increase the kinetic term. Thus $\Delta V_{\mathrm{clamp},k}=\tilde{V}_{k+1}-V_{k+1}\ge 0$ and $W_{k+1}\le\tilde{W}_{k+1}$, preserving~\eqref{eq:thm_exact}--\eqref{eq:thm_sum} for the \emph{pre-clamp} supply $\Delta t\,\tilde{\mathbf{v}}_{k+1}^\top\mathbf{F}_{\mathrm{eff},k}$. \textbf{Port distinction:} Because $\tilde{\mathbf{v}}_{k+1}^\top\mathbf{F}_{\mathrm{eff},k}$ is sign-indefinite, scaling velocity by $c<1$ (or zeroing it) does \emph{not} automatically preserve the bound for the \emph{post-clamp} supply $\Delta t\,(\mathbf{v}_{k+1}^+)^\top\mathbf{F}_{\mathrm{eff},k}$. Safety clamps are therefore placed \emph{outside} the guaranteed output port in Fig.~\ref{fig:block} and audited separately in Exp.~6 (Test~B3). Likewise, the outer physical loop (DLS-IK, joint servo bandwidth, wrist F/T LPF/deadband, transport delay $z^{-d}$, and nonlinear contact impacts) lies outside Theorem~\ref{thm:sie_passivity} and is evaluated empirically in Section~\ref{sec:exp4}.
\end{proposition}

\section{Experimental Validation in MuJoCo}

We evaluate the controller on a 6-DoF UR5e-inspired cobot in MuJoCo~\cite{todorov2012mujoco} ($\Delta t=2\text{ ms}$ nominal, \texttt{implicitfast} integrator, elliptic friction cone, \texttt{impratio=10}) across six experiments: baseline ablations (Exp.~1), passivity-certificate boundary sweep (Exp.~2), parameter sensitivity (Exp.~3), 10-seed coupled 6-DoF multi-mode delay tests (Exp.~4), CPU timing profiling (Exp.~5), and dedicated protection-branch activation tests (Exp.~6). Table~\ref{tab:modes} lists the complete translational and rotational admittance parameters, safety bounds, tank limits, filter constants, and per-mode $\Delta t_{\mathrm{crit}}$ values. Throughout, we report the \emph{exact discrete SIE passivity violation} on the pre-clamp internal port:
\begin{equation*}
  \mathcal{V}_{\max} = \max_{1\le k\le N} \max\!\left(0,\,(W_k-W_0)-\sum_{j=0}^{k-1}\Delta t\,\tilde{\mathbf{v}}_{j+1}^\top\mathbf{F}_{\mathrm{eff},j}\right).
\end{equation*}
For controllers without a tank, $T_k$ is treated as constant and therefore cancels from $W_k-W_0$. In the updated benchmark suite, $\mathcal{V}_{\max}$ is evaluated at \emph{every discrete control tick} ($k=1,\dots,N$) for all controllers across all experiments (no decimation is used for violation metrics or plotted S2 passivity traces); per-tick passivity percentage uses tolerance $10^{-6}\text{ J}$, and valve throttling counts ticks with $\alpha_{\mathrm{tank},k}<0.999$. A separate unrounded, every-tick instrumentation audit across all proposed-controller runs in Exps.~1, 3, and 4 confirmed zero lower-bound projection activations, zero post-projection guard activations, zero velocity/offset clamp activations, and every-tick maximum margins $\le 0.0\text{ J}$ (strictly $-2.18\times 10^{-6}\text{ J}$ in S3, and $0.0\text{ J}$ at the initial zero-work step in S1, S2, S4, and Exps.~3--4). Zero table entries denote no positive violation at the displayed decimal precision; rounded entries are not claims of exact floating-point equality.

\begin{table*}[t]
\centering
\caption{Complete Admittance Mode Parameters and Bounds Across Exps.~1--5 (Rotational defaults for all modes: $M_r=0.35\text{ kg}\cdot\text{m}^2$, $B_r=4.5\text{ N}\cdot\text{m}\cdot\text{s/rad}$, $K_r=20.0\text{ N}\cdot\text{m/rad}$, $\Delta t_{\mathrm{crit}}=115.6\text{ ms}$; torque deadband $0.05\text{ N}\cdot\text{m}$).}
\label{tab:modes}
\footnotesize
\renewcommand{\arraystretch}{0.92}
\setlength{\tabcolsep}{7.0pt}
\begin{tabular}{lccccc}
\toprule
Scenario / Mode (Axes) & $M$ (kg) & $B$ ($\text{N}\cdot\text{s/m}$) & $K$ (N/m) & $T_0 / T_{\max}$ (J) & $\Delta t_{\mathrm{crit}}$ (ms) \\
\midrule
S1 Soft ($X,Y,Z$) & 4.0 & 28.0 & 40.0 & 0.25 / 0.80 & 237.3 \\
S1 Stiff ($X,Y,Z$) & 4.0 & 50.0 & 360.0 & 0.25 / 0.80 & 101.5 \\
S2/S3 Soft ($X,Y,Z$) & 1.5 & 28.0 & 40.0 & 0.08 / 0.80 & 99.5 \\
S2/S3 Stiff ($X,Y,Z$) & 8.5 & 50.0 & 360.0 & 0.08 / 0.80 & 152.9 \\
S4 Fragile ($X,Y$ / $Z$) & 4.0 / 6.5 & 55.0 / 110.0 & 180.0 / 95.0 & 0.50 / 2.00 & 117.5 / 112.4 \\
S4 Free ($X,Y,Z$) & 4.0 & 60.0 & 280.0 & 0.50 / 2.00 & 101.7 \\
Exp.~4 Free ($X,Y,Z$) & 4.0 & 60.0 & 280.0 & 0.25 / 1.50 & 101.7 \\
Exp.~4 Fragile ($X,Y,Z$) & 6.5 & 110.0 & 95.0 & 0.25 / 1.50 & 112.4 \\
Exp.~4 Guide ($X,Y,Z$) & 3.0 & 42.0 & 0.0 & 0.25 / 1.50 & 142.9 \\
Exp.~5 Init / Hi / Lo & 4.0 / 7.0 / 2.0 & 55.0 / 80.0 / 35.0 & 180.0 / 360.0 / 60.0 & 0.08 / 0.80 & 117.5 / 125.6 / 104.1 \\
Exp.~2 Stress ($X,Y,Z$) & 1.0 & 120.0 & 200--1200 & 0.10 / 2.00 & 15.38 \\
\midrule
\multicolumn{6}{l}{Floors: $K_{\min}=0$, $m_{\mathrm{lb}}=0.1$, $b_{\mathrm{lb}}=0.5$; $T_{\min}=0.02\text{ J}$; LPF $\tau=15\text{ ms}$ (S4 fragile: $25\text{ ms}$).} \\
\multicolumn{6}{l}{Clamps: $\|\mathbf{e}_{p}\|\le 0.28\text{ m}$, $\|\mathbf{e}_{r}\|\le 0.65\text{ rad}$, $\|\mathbf{v}_{p}\|\le 0.60\text{ m/s}$, $\|\mathbf{v}_{r}\|\le 1.50\text{ rad/s}$.} \\
\bottomrule
\end{tabular}
\end{table*}

\subsection{Exp.~1: Five-Controller Comparison Across Four Scenarios}
We compare five controllers: (i)~\texttt{abrupt\_switching} ($\tau=0$, no tank); (ii)~\texttt{smooth\_no\_tank} ($\tau=0.15\text{ s}$, no tank); (iii)~\texttt{k\_only\_ablation} ($\tau=0.15\text{ s}$, a stiffness-only tank ablation adapted from~\cite{ferraguti2013tank}, not a full reproduction of~\cite{ferraguti2015energy} or~\cite{talignani2017admittance}); (iv)~\texttt{high\_damping\_b120} (constant $B=120\text{ N}\cdot\text{s/m}$, no tank; a high-damping comparison inspired by~\cite{kronander2016stability}, not a reproduction of its complete variable-impedance conditions); and (v)~\texttt{energy\_tank\_sie\_ours} (exact SIE joint $K+M$ gating). Four MuJoCo scenarios stress different regimes:
\begin{itemize}
  \item \textbf{S1 (1D $K$-Pump):} $K_x:40\leftrightarrow 360\text{ N/m}$, $M_x=4.0\text{ kg}$, $F_x=14\sin(\pi t)\text{ N}$ ($8\text{ s}$, $T_0=0.25\text{ J}$, stiff when $|\sin(\pi(t-0.18))|>0.72$, deadband $0.25\text{ N}$).
  \item \textbf{S2 (1D $K+M$-Pump):} Simultaneous $K_x:40\leftrightarrow 360\text{ N/m}$ and $M_x:1.5\leftrightarrow 8.5\text{ kg}$ under $F_x=14\sin(\pi t)\text{ N}$ ($8\text{ s}$, $T_0=0.08\text{ J}$, stiff when $|\sin(\pi(t-0.14))|>0.62$, deadband $0.25\text{ N}$).
  \item \textbf{S3 (3D Coupled $K+M$-Pump):} Phase-shifted sinusoidal excitation $[14\sin(\pi t),\,11.9\sin(\pi t+1.05),\,9.8\sin(\pi t+2.10)]\text{ N}$ on $X,Y,Z$ with concurrent $K+M$ modulation (stiff when $|\sin(\pi(t-0.14))|>0.58$, $8\text{ s}$, $T_0=0.08\text{ J}$).
  \item \textbf{S4 (Active-Contact Stiffening):} $3.0\text{ s}$ MuJoCo contact run with compliant tabletop pad ($z=0.55\text{ m}$, \texttt{solref="0.02 1.0"}, friction $0.20,0.005,0.001$); raised-cosine approach from $(0.52,0,0.60)$ to $(0.52,0,0.542)\text{ m}$ over $0\text{--}1.0\text{ s}$ in \texttt{fragile\_contact} ($K_z=95\text{ N/m}$, deadband $0.20\text{ N}$), switching to \texttt{free} ($K_z=280\text{ N/m}$, deadband $0.40\text{ N}$) at $t=1.6\text{ s}$.
\end{itemize}

\begin{table}[t]
\centering
\caption{Exp.~1: Five-Controller Comparison Across Scenarios S1--S4 ($T_{\min}=0.02\text{ J}$, $\beta=0.85$, $\Delta t=2\text{ ms}$).}
\label{tab:exp1}
\setlength{\tabcolsep}{2.8pt}
\resizebox{\columnwidth}{!}{%
\begin{tabular}{lccccccc}
\toprule
Controller & S1 Viol. & S2 Viol. & S2 Inj. & S2 RMS & S2 $a_{\max}$ & S3 Viol. & S4 $|dF_z/dt|$ \\
 & (J) & (J) & (J) & Defl.(mm) & ($\text{m/s}^2$) & (J) & (N/s) \\
\midrule
\texttt{abrupt\_switching} & 0.2116 & 0.4744 & 5.5222 & 43.8 & 4.06 & 1.4061 & 226.9 \\
\texttt{smooth\_no\_tank} & 0.1612 & 0.2880 & 6.1174 & 50.6 & 1.94 & 0.3915 & 223.4 \\
\texttt{k\_only\_ablation} & \textbf{0.0000} & 0.0396 & 1.0735 & 50.9 & 1.94 & \textbf{0.0000} & 223.4 \\
\texttt{high\_damping\_b120} & \textbf{0.0000} & \textbf{0.0000} & 0.5237 & 21.8 & \textbf{0.35} & \textbf{0.0000} & \textbf{84.1} \\
\texttt{energy\_tank\_sie\_ours} & \textbf{0.0000} & \textbf{0.0000} & \textbf{0.0000} & \textbf{51.2} & 1.94 & \textbf{0.0000} & 223.4 \\
\bottomrule
\end{tabular}}
\end{table}

\begin{figure*}[t]
  \centering
  \includegraphics[width=0.89\textwidth]{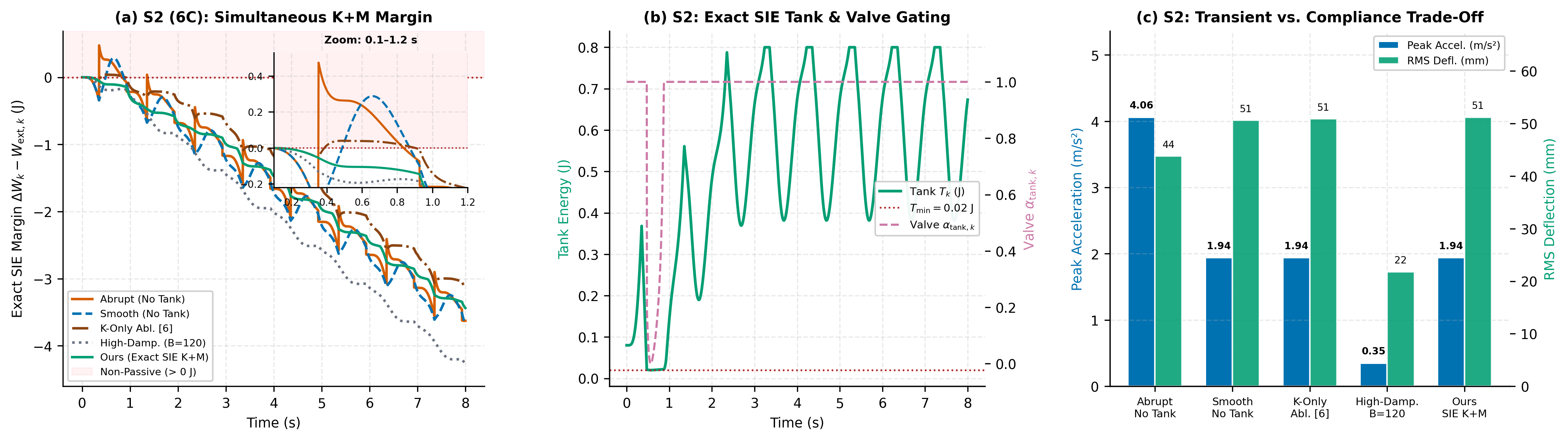}
  \caption{Exp.~1 Scenario S2 (simultaneous cyclic $K+M$ pumping, full-rate every-tick traces): (a)~Exact SIE passivity margin; the inset highlights abrupt ($+0.474\text{ J}$), smooth ($+0.288\text{ J}$), and stiffness-only ablation~\cite{ferraguti2013tank} ($+0.040\text{ J}$) crossing into the non-passive region ($>0\text{ J}$), while our joint SIE valve stays $\le 0\text{ J}$. (b)~Tank energy $T_k$ and valve $\alpha_{\mathrm{tank},k}$ throttling to $0$ at $T_{\min}=0.02\text{ J}$. (c)~Peak acceleration vs.\ RMS compliant deflection across all five controllers.}
  \label{fig:exp1}
\end{figure*}

Table~\ref{tab:exp1} and Fig.~\ref{fig:exp1} reveal three key findings:
\begin{enumerate}
  \item In S1 (stiffness-only), both \texttt{k\_only\_ablation} and our controller show no positive violation at the reported precision ($0.0000\text{ J}$), whereas abrupt ($+0.2116\text{ J}$) and unguarded smooth switching ($+0.1612\text{ J}$) violate passivity.
  \item In S2 (simultaneous $K+M$ pumping), \textbf{\texttt{k\_only\_ablation} violates discrete passivity by $+0.0396\text{ J}$} ($1.0735\text{ J}$ uncompensated inertia energy injected, $93.6\%$ ticks passive), isolating the effect of omitting inertia gating in this ablation. Our joint valve reports \textbf{$0.0000\text{ J}$ violation} at the displayed precision ($100.0\%$ of ticks non-violating) while throttling only $5.0\%$ of ticks.
  \item \texttt{high\_damping\_b120} reports no positive violation with constant high damping but reduces RMS deflection from $51.2\text{ mm}$ to $21.8\text{ mm}$ ($57\%$ compliance loss). Our controller attains \textbf{$2.35\times$ the RMS deflection} alongside a $52\%$ peak acceleration reduction vs.\ abrupt switching ($4.06\to 1.94\text{ m/s}^2$). In S3 (3D coupled $K+M$), our controller reports $\mathcal{V}_{\max}=0.0000\text{ J}$ versus $+1.4061\text{ J}$ for abrupt switching and $+0.3915\text{ J}$ for smooth switching.
\end{enumerate}
In S4, the proposed, smooth, and stiffness-only controllers have the same reported force-rate value ($223.4\text{ N/s}$). This scenario therefore does not demonstrate a contact-force advantage over smooth switching; the high-damping baseline attains $84.1\text{ N/s}$ at the compliance cost quantified in S2.

\subsection{Exp.~2: Sampling-Period Sweep and Certificate Boundary}
To examine consistency with Corollary~\ref{cor:dt_bound}, we sweep $\Delta t\in\{1,2,4,8,12,14,16,20\}\text{ ms}$ over $4.0\text{ s}$ on a stiff/light stress configuration ($K_{\max}=1200\text{ N/m}$, $B=120\text{ N}\cdot\text{s/m}$, $M=1.0\text{ kg}$, $F_x=18\sin(3\pi t)\text{ N}$, square target switching between $200$ and $1200\text{ N/m}$ when $|\sin(2\pi t)|>0.5$ with $\tau=0.05\text{ s}$, divergence threshold $\max_i|e_i|>10\text{ m}$), giving the analytical \emph{passivity-certificate boundary} $\Delta t_{\mathrm{crit}}=15.38\text{ ms}$. We compare naive continuous dissipation harvesting ($\beta\mathbf{v}_k^\top B\mathbf{v}_k\Delta t$) against our exact $B_{\mathrm{eff},k+1}$ harvester (with $\beta=0.98$ to isolate discretization error).

\begin{table}[t]
\centering
\caption{Exp.~2: Sampling-Period Sweep ($\Delta t_{\mathrm{crit}}=15.38\text{ ms}$, $K=1200\text{ N/m}$, $B=120\text{ N}\cdot\text{s/m}$, $M=1.0\text{ kg}$).}
\label{tab:exp2}
\setlength{\tabcolsep}{4pt}
\resizebox{\columnwidth}{!}{%
\begin{tabular}{cccc}
\toprule
$\Delta t$ (ms) & $\min(B_{\mathrm{eff}}/B)$ & Naive $B$-Harvest Viol. (J) & Exact SIE Viol. (J) \\
\midrule
1.0 & $+0.9350$ & 0.00002 & \textbf{0.00000} \\
2.0 & $+0.8700$ & 0.00017 & \textbf{0.00000} \\
4.0 & $+0.7400$ & 0.00124 & \textbf{0.00000} \\
8.0 & $+0.4800$ & 0.00830 & \textbf{0.00000} \\
12.0 & $+0.2200$ & 0.01681 & \textbf{0.00000} \\
14.0 & $+0.0900$ & 0.02429 & \textbf{0.00000} \\
16.0 ($>\Delta t_{\mathrm{crit}}$) & $-0.0400$ & 2409.013 & \textbf{0.00000}$^*$ \\
20.0 ($>\Delta t_{\mathrm{crit}}$) & $-0.2997$ & Diverged & Diverged \\
\bottomrule
\end{tabular}}
\vspace{2pt}
\begin{minipage}{\columnwidth}
\footnotesize $^*$The $16\text{ ms}$ case violates $B_{\mathrm{eff}}\succeq0$ and is outside Theorem~\ref{thm:sie_passivity}; its zero entry is an empirical observation, not a guaranteed bound.
\end{minipage}
\end{table}

\begin{figure*}[t]
  \centering
  \includegraphics[width=0.86\textwidth]{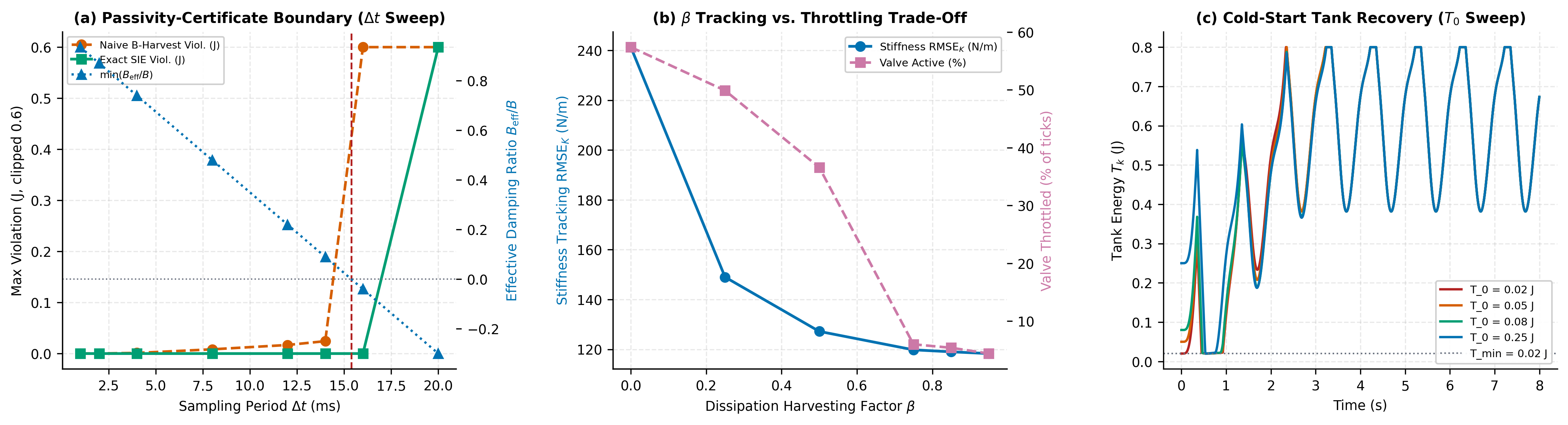}
  \caption{(a)~Exp.~2 sampling-period sweep showing naive continuous harvesting leaking energy below the passivity-certificate boundary $\Delta t_{\mathrm{crit}}=15.38\text{ ms}$ and exploding above it, while exact SIE reports $0.0000\text{ J}$ at displayed precision below the certificate boundary; points with $B_{\mathrm{eff}}<0$ lie outside the theorem. (b)~Exp.~3a harvesting factor $\beta$ trade-off between stiffness tracking $\mathrm{RMSE}_K$ and valve throttling fraction. (c)~Exp.~3b cold-start tank recovery from depleted $T_0=T_{\min}=0.02\text{ J}$ up to $T_0=0.25\text{ J}$.}
  \label{fig:exp23}
\end{figure*}

Table~\ref{tab:exp2} and Fig.~\ref{fig:exp23}(a) are consistent with Theorem~\ref{thm:sie_passivity} over the tested range: naive continuous harvesting produces positive violations at every tested sampling period below the boundary (from $0.00002\text{ J}$ at $1\text{ ms}$ to $0.02429\text{ J}$ at $14\text{ ms}$), whereas the exact SIE harvester reports no positive violation at the displayed precision for those cases. The sampled periods $14$ and $16\text{ ms}$ bracket, rather than exactly identify, the analytical $15.38\text{ ms}$ passivity-certificate boundary. At $16\text{ ms}$, $B_{\mathrm{eff}}<0$, so the theorem's assumptions fail; the reported zero is only an empirical outcome with clamped harvesting. Both controllers diverge in the reported $20\text{ ms}$ run, and no passivity or stability claim is made beyond the theorem's conditions.

\subsection{Exp.~3: Parameter Sensitivity and Operating-Grid Sweep}
Table~\ref{tab:exp3} and Fig.~\ref{fig:exp23}(b,c) evaluate sensitivity in Scenario S2:
\begin{itemize}
  \item \emph{Harvesting Factor $\beta$:} Increasing $\beta$ from $0.00$ (purely depleting tank) to $0.95$ monotonically lowers stiffness tracking $\mathrm{RMSE}_K$ from $241.3$ to $118.3\text{ N/m}$, inertia $\mathrm{RMSE}_M$ from $5.28$ to $2.59\text{ kg}$, and valve-active ticks from $57.4\%$ to $4.4\%$, while keeping $\mathcal{V}_{\max}=0.00000\text{ J}$ throughout. We choose $\beta=0.85$ as a balanced default retaining $15\%$ net dissipation margin.
  \item \emph{Cold-Start $T_0$ Depletion:} Even starting completely depleted at $T_0=T_{\min}=0.02\text{ J}$, the tank harvests dissipation and recovers within $1\text{ s}$ in this scenario ($\mathrm{RMSE}_K=119.4\text{ N/m}$, $5.8\%$ throttled, $\mathcal{V}_{\max}=0.00000\text{ J}$).
  \item \emph{$4\times 4$ Excitation Grid:} Across all $16$ combinations of $f_{\mathrm{ext}}\in\{0.25,0.5,1.0,2.0\}\text{ Hz}$ and $F_0\in\{6,10,14,20\}\text{ N}$, the maximum reported violation is $0.000000\text{ J}$ at the displayed precision.
\end{itemize}

\begin{table}[t]
\centering
\caption{Exp.~3: Sensitivity to Harvesting Factor $\beta$ ($T_0=0.05\text{ J}$) and Cold-Start Energy $T_0$ ($\beta=0.85$) in Scenario S2.}
\label{tab:exp3}
\setlength{\tabcolsep}{4pt}
\resizebox{\columnwidth}{!}{%
\begin{tabular}{ccccc}
\toprule
$\beta$ (Exp.~3a) & $\mathrm{RMSE}_K$ (N/m) & $\mathrm{RMSE}_M$ (kg) & Throttled (\%) & Viol. (J) \\
\midrule
0.00 & 241.3 & 5.28 & 57.4 & \textbf{0.00000} \\
0.25 & 149.0 & 3.26 & 49.9 & \textbf{0.00000} \\
0.50 & 127.2 & 2.78 & 36.6 & \textbf{0.00000} \\
0.75 & 119.8 & 2.62 & 6.0 & \textbf{0.00000} \\
0.85 (default) & 119.0 & 2.60 & 5.4 & \textbf{0.00000} \\
0.95 & 118.3 & 2.59 & 4.4 & \textbf{0.00000} \\
\midrule
$T_0$ (J, Exp.~3b) & $\mathrm{RMSE}_K$ (N/m) & $\mathrm{RMSE}_M$ (kg) & Throttled (\%) & Viol. (J) \\
\midrule
0.02 ($=T_{\min}$) & 119.4 & 2.61 & 5.8 & \textbf{0.00000} \\
0.08 & 118.6 & 2.59 & 5.0 & \textbf{0.00000} \\
0.25 & 117.3 & 2.57 & 2.8 & \textbf{0.00000} \\
0.50 & 116.9 & 2.56 & 0.0 & \textbf{0.00000} \\
\bottomrule
\end{tabular}}
\end{table}

\subsection{Exp.~4: Coupled 6-DoF Multi-Mode Schedule and Delay}\label{sec:exp4}
To evaluate the \emph{outer physical/sensor loop} outside Theorem~\ref{thm:sie_passivity}, we drive the full MuJoCo cobot with wrist F/T Gaussian noise ($\sigma_F=0.15\text{ N}$, $\sigma_T=0.015\text{ N}\cdot\text{m}$) across $10$ random seeds (\texttt{default\_rng(0..9)}) per delay through a four-mode sequence: \texttt{free} ($0\text{--}1.5\text{ s}$, nominal home pose) $\to$ \texttt{fragile\_contact} ($1.5\text{--}3.5\text{ s}$, raised-cosine descent to $(0.52,0,0.546)\text{ m}$ over $1.2\text{ s}$) $\to$ \texttt{hand\_guiding} ($3.5\text{--}5.5\text{ s}$, $K_{xyz}=0$, reference stepped $+9\text{ cm}$ in $Z$ under an $F_x=8\sin(\pi(t-3.5))\text{ N}$ human push) $\to$ \texttt{free} restiffening ($5.5\text{--}7.5\text{ s}$), across transport delays $d\in\{0,2,4,6\}\text{ ms}$.

\begin{figure*}[t]
  \centering
  \includegraphics[width=0.75\textwidth]{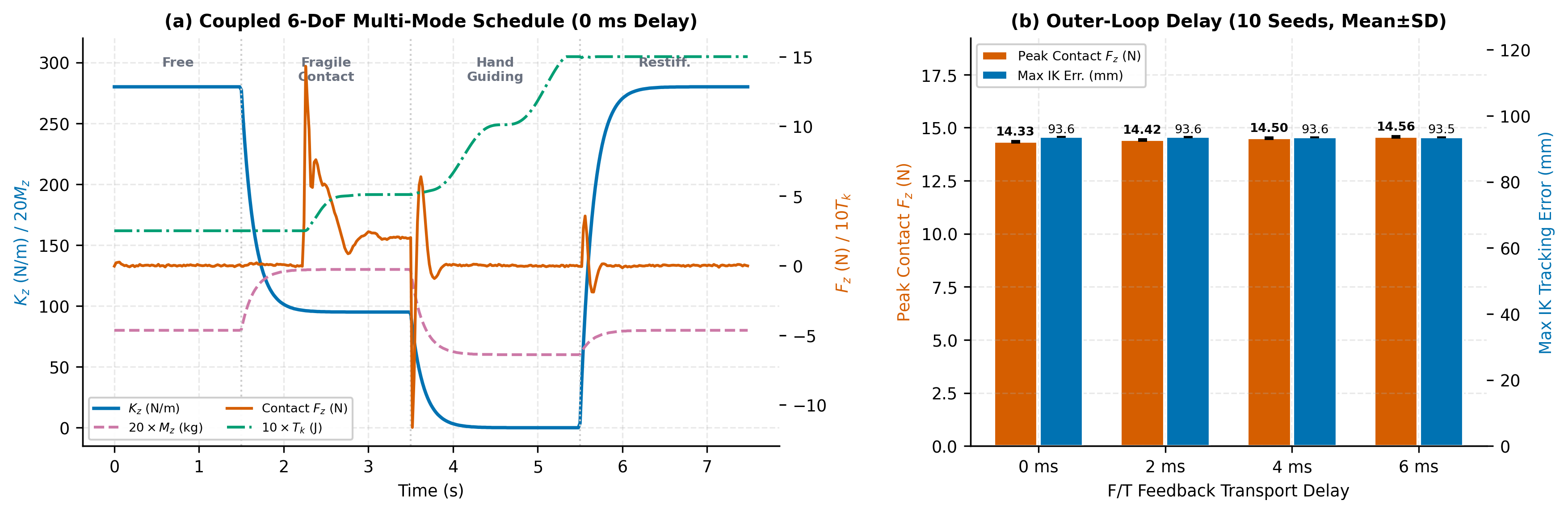}
  \caption{Exp.~4: (a)~Coupled 6-DoF multi-mode trajectory ($K_z, 20M_z, F_z, 10T_k$) at $0\text{ ms}$ delay (seed 7) showing smooth stiffness/inertia transitions and tank replenishment during contact and hand-guiding. (b)~Outer-loop peak contact force and max IK tracking error across F/T transport delays $d\in\{0,2,4,6\}\text{ ms}$ ($10$ seeds, mean $\pm 1\text{ SD}$).}
  \label{fig:exp4}
\end{figure*}

\begin{table}[t]
\centering
\caption{Exp.~4: Outer-Loop Multi-Mode Behavior Under F/T Transport Delay ($10$ Seeds, Mean $\pm$ SD; $\sigma_F=0.15\text{ N}$).}
\label{tab:exp4}
\setlength{\tabcolsep}{3.0pt}
\resizebox{\columnwidth}{!}{%
\begin{tabular}{ccccc}
\toprule
Delay $d$ (ms) & Max Virt.\ Viol.\ (J) & Peak $F_z$ (N) & Max IK Err.\ (mm) & $\min(B_{\mathrm{eff}}/B)$ \\
\midrule
0.0 & \textbf{0.00000} & $14.33\pm 0.04$ & $93.60\pm 0.01$ & 0.9803 \\
2.0 & \textbf{0.00000} & $14.42\pm 0.04$ & $93.58\pm 0.01$ & 0.9803 \\
4.0 & \textbf{0.00000} & $14.50\pm 0.04$ & $93.56\pm 0.01$ & 0.9803 \\
6.0 & \textbf{0.00000} & $14.56\pm 0.04$ & $93.54\pm 0.01$ & 0.9803 \\
\bottomrule
\end{tabular}}
\end{table}

Table~\ref{tab:exp4} and Fig.~\ref{fig:exp4} show bounded responses across all $40$ runs ($10$ seeds $\times$ $4$ delays) with $0.00000\text{ J}$ virtual internal-port violation and a gentle $+1.6\%$ rise in mean peak $F_z$ ($14.33\to 14.56\text{ N}$, SD $0.04\text{ N}$). Notably, we transparently observe a peak $93.6\text{ mm}$ IK tracking lag and $14.3\text{ N}$ transient caused by the \emph{intentional} discontinuous $9\text{ cm}$ step in nominal reference $\mathbf{x}_d$ at the mode transition $t=3.5\text{ s}$ (before trajectory blending), illustrating that passivity of the virtual internal port alone does not prevent contact-force spikes under discontinuous reference commands. These tested delay cases do not establish delay-independent closed-loop passivity or safety.

\subsection{Exp.~5: Computational Overhead Profiling}
Single-run CPU profiling over $N=2000$ ticks (0 warmup iterations, \texttt{time.perf\_counter\_ns()}, Intel Core~i7-12700H, Windows~11 build~26300, Python~3.13.12, MuJoCo~4.2.0, NumPy~2.4.4; Table~\ref{tab:exp5}) compares pure admittance ($62.9\,\mu\text{s}$ mean) with admittance plus the SIE tank and post-projection budget guard ($76.0\,\mu\text{s}$ mean, $+13.1\,\mu\text{s}$ observed mean difference). The full coupled loop (F/T gravity compensation + SIE tank + 10-iteration DLS-IK) averages $0.100\text{ ms}$ (p95 $0.118\text{ ms}$, max $0.601\text{ ms}$ with Python GC enabled; mean $0.109\text{ ms}$, p95 $0.136\text{ ms}$, max $0.688\text{ ms}$ with GC disabled). Because Python garbage collection and OS scheduling introduce tail jitter (an earlier GC-enabled run reached $2.418\text{ ms}$, exceeding the $2.000\text{ ms}$ cycle budget), these platform-dependent, single-run Python timings do not establish statistical overhead bounds, worst-case execution time, hard-real-time schedulability, or embedded hardware performance.

\begin{table}[t]
\centering
\caption{Exp.~5: Measured CPU Runtime Over $N=2000$ Ticks (500 Hz Budget: $2000\,\mu\text{s}$; Python~3.13.12, MuJoCo~4.2.0, i7-12700H).}
\label{tab:exp5}
\setlength{\tabcolsep}{3.5pt}
\resizebox{\columnwidth}{!}{%
\begin{tabular}{lccc}
\toprule
Configuration & Mean & p95 & Max \\
\midrule
Admittance only (no tank) & $62.9\,\mu\text{s}$ & $74.2\,\mu\text{s}$ & $546.6\,\mu\text{s}$ \\
Admittance + Exact SIE Tank & $76.0\,\mu\text{s}$ & $105.2\,\mu\text{s}$ & $1477.0\,\mu\text{s}$ \\
Full L3 (F/T + Tank + IK, GC on) & $0.100\text{ ms}$ & $0.118\text{ ms}$ & $0.601\text{ ms}$ \\
Full L3 (F/T + Tank + IK, GC off) & $0.109\text{ ms}$ & $0.136\text{ ms}$ & $0.688\text{ ms}$ \\
\bottomrule
\end{tabular}}
\end{table}

\subsection{Exp.~6: Protection-Branch Activation and Ablation Tests}
Because Exps.~1, 3, and 4 never triggered lower-bound projection, $\gamma_k$, or safety clamps, we add four targeted tests (B1--B4, Table~\ref{tab:exp6}) that explicitly activate every protective path of Algorithm~1. Tests B1 and B4 are synthetic numerical branch tests that bypass the first-order mode scheduler (limiting case $\tau=0$, directly injecting the listed parameter increments) to isolate the projection, rescaling, and rejection branches, whereas B2 ($\tau=0.05\text{ s}$) and B3 run under standard parameter scheduling:
\begin{itemize}
  \item \textbf{B1 ($\gamma_k$ Post-Projection Guard):} $20$ ticks starting at $K_x=0$, $M_x=1.0\text{ kg}$, $e_x=1.0\text{ m}$, $v_x=1.0\text{ m/s}$, $E_{\mathrm{avail}}=0.10\text{ J}$, targeting $K_x=-2.0\text{ N/m}$ (clipped at $0$) and $M_x=3.4\text{ kg}$ ($\Delta E_{K,\mathrm{des}}=-1.0\text{ J}$, $\Delta E_{M,\mathrm{des}}=+1.2\text{ J}$, net $+0.2\text{ J}$, $\alpha=0.5$). Without $\gamma_k$, clipping makes the realized increment $+0.6\text{ J}>0.10\text{ J}$, causing a $+0.4780\text{ J}$ violation; adding $\gamma_k$ activates $14$ guards across $20$ clips and reports $0.000000\text{ J}$ violation ($\min T_k=0.0407\text{ J}$).
  \item \textbf{B2 (Strict Pre-Flow vs.\ Concurrent Borrowing):} $10$ ticks from an empty tank ($T_0=T_{\min}=0.02\text{ J}$), $v_{x,0}=0.45\text{ m/s}$, $e_{x,0}=0.08\text{ m}$, ramping $K:40\!\to\!360$, $M:1.5\!\to\!8.5$ under braking force $F_x=-120\text{ N}$. The concurrent-borrowing ablation adds anticipated dissipation $E_{\mathrm{borrow},k}=\beta\Delta t\,\mathbf{v}_k^\top\max(0,B_{\mathrm{eff},k})\mathbf{v}_k$ (evaluated from pre-flow $\mathbf{v}_k$ and pre-update $(K_k,B_k,M_k)$) to the Stage~(i) budget $E_{\mathrm{avail},k}=(T_k-T_{\min})+E_{\mathrm{borrow},k}$, violating passivity by $+0.003390\text{ J}$; strict pre-flow gating throttles $\alpha_{\mathrm{tank},k}=0$ and holds $0.000000\text{ J}$.
  \item \textbf{B3 (Velocity/Offset Clamps \& Dual-Port Audit):} High-impulse step ($F_x=+180\text{ N}$ for $0.55\text{ s}$, then $-120\text{ N}$ for $0.20\text{ s}$, $K_x=40$, $B_x=15$, $M_x=1.5$) activates both velocity ($267$ ticks) and offset ($104$ ticks) clamps, dropping $60.13\text{ J}$ cumulatively while satisfying per-tick non-expansiveness across all $400$ ticks ($\min_k\Delta V_{\mathrm{clamp},k}=0.000000\text{ J}$ overall; $0.043037\text{ J}$ over clamp-active ticks; zero post-clamp storage increase on every tick) and $0.000000\text{ J}$ on the guaranteed pre-clamp port. (Although the post-clamp audit also reports $0.000000\text{ J}$ for this pulse, Proposition~\ref{prop:scope} does not guarantee post-clamp passivity in general.)
  \item \textbf{B4 (Float64 Rejection Backstop):} At synthetic parameters ($M_0=8.5\text{ kg}$, $\Delta M=1.86\text{ kg}$, $K_0=0$, $K_{\mathrm{tgt}}=-2.0\text{ N/m}$, $e_x=1.0\text{ m}$, $v_x=1.6\text{ m/s}$, $E_{\mathrm{avail}}=0.0513\text{ J}$), IEEE-754 rounding leaves $\Delta E_{\mathrm{real},k}>E_{\mathrm{avail},k}+10^{-15}\text{ J}$ after $\gamma_k$ scaling; the backstop triggers once, freezes $(K_{k+1},M_{k+1})=(K_k,M_k)$, and reports $0.000000\text{ J}$ violation.
\end{itemize}

\begin{table}[t]
\centering
\caption{Exp.~6: Dedicated Protection-Branch Activation and Ablation Results (Tests B1--B4).}
\label{tab:exp6}
\setlength{\tabcolsep}{3.0pt}
\resizebox{\columnwidth}{!}{%
\begin{tabular}{llcccc}
\toprule
Test & Variant & Triggers & $\min_k\Delta V_{\mathrm{clamp},k}$ & $\mathcal{V}_{\max}^{\mathrm{pre}}$ (J) & Notes \\
\midrule
B1 & $\alpha$-only (no $\gamma_k$) & 1 clip & --- & 0.477961 & $\min T=0.0957\text{ J}$ \\
B1 & $\alpha+\gamma_k$ (ours) & 20 clips, 14 guards & --- & \textbf{0.000000} & $\min T=0.0407\text{ J}$ \\
B2 & Concurrent borrow & $\min\alpha=0.015$ & --- & 0.003390 & Adds $E_{\mathrm{borrow},k}$ \\
B2 & Strict pre-flow (ours) & $\min\alpha=0.000$ & --- & \textbf{0.000000} & $\min T=0.0200\text{ J}$ \\
B3 & Vel.\ + offset clamps & 267 vel., 104 off. & $\ge 0.000\text{ J}$ ($0.043$ act.) & \textbf{0.000000} & $\Sigma=60.13\text{ J}$; $\mathcal{V}_{\max}^{\mathrm{post}}=0$ \\
B4 & Float64 rejection & 1 guard, 1 reject & --- & \textbf{0.000000} & $K,M$ frozen \\
\bottomrule
\end{tabular}}
\end{table}

\section{Discussion and Scope Boundaries}

This work deliberately separates mathematical passivity guarantees from system-level safety certification:
\begin{enumerate}
  \item \emph{Internal Port vs.\ Clamped/Physical Loop:} Theorem~\ref{thm:sie_passivity} establishes passivity strictly for the discrete \emph{pre-clamp internal port} $(\mathbf{F}_{\mathrm{eff},k}\mapsto\tilde{\mathbf{v}}_{k+1})$. It does \emph{not} automatically certify the post-clamp velocity port (Proposition~\ref{prop:scope}), unmodeled joint-servo compliance, sensor LPF phase lag, fieldbus delay, or discontinuous reference jumps (as shown by the $14.3\text{ N}$ contact transient in Exp.~4).
  \item \emph{Passivity vs.\ Biomechanical Safety:} Passivity restricts net energy exchange; it does not by itself bound impact force or ISO/TS~15066~\cite{iso15066} pain-onset compliance. Integrating explicit PFL energy caps~\cite{nini2025art} alongside smooth reference blending is a natural companion layer.
  \item \emph{Simulation Scope and Next Steps for Journal Extension:} All experiments run in MuJoCo with calibrated F/T noise and injected transport delays, and the comparisons in Exp.~1 are restricted to a stiffness-only ablation and a fixed high-damping baseline rather than full reproductions of~\cite{ferraguti2015energy,talignani2017admittance}. Planned extensions prior to journal submission include: (a)~direct comparison against variable-inertia/joint-parameter energy-tank baselines adapted from~\cite{ferraguti2015energy,talignani2017admittance}; (b)~hardware-in-the-loop and physical 6-DoF cobot validation (actuator friction, encoder quantization, real-time OS timing); (c)~an explicit supervisory fallback when $B_{\mathrm{eff},k+1}\not\succeq 0$ (holding parameters, raising damping, or bounding stiffness); and (d)~generalization to non-diagonal SPD matrices.
\end{enumerate}

\section{Conclusion}

We presented an exact finite-$\Delta t$ discrete energy ledger and two-stage energy-tank gating scheme for explicit-damping semi-implicit Euler variable admittance control with diagonal parameters. Building on continuous-time variable-inertia tanks and prior SIE implementations, the formulation pairs a strictly pre-flow joint $K+M$ valve with a post-projection convex-rescaling guard ($\gamma_k$), a float64 rejection backstop, and an effective-damping harvester retaining its explicit nonnegative residual $R_k$. Theorem~\ref{thm:sie_passivity} proves conditional passivity for the \emph{pre-clamp internal port} $(\mathbf{F}_{\mathrm{eff},k}\mapsto\tilde{\mathbf{v}}_{k+1})$ when $B_{\mathrm{eff},k+1}\succeq 0$, while Proposition~\ref{prop:scope} cleanly separates post-step safety clamps outside the output port. In MuJoCo ablations, a stiffness-only tank ablation violates passivity by $0.0396\text{ J}$ under concurrent $K+M$ modulation, whereas our controller reports $0.0000\text{ J}$ at displayed precision and higher compliance than a fixed high-damping comparison. Dedicated branch tests (Exp.~6) verify the $\gamma_k$ guard, strict pre-flow rule, velocity/offset clamps, and float64 rejection backstop. Sampling-period results bracket the $15.38\text{ ms}$ passivity-certificate boundary, and 10-seed delay tests confirm bounded outer-loop behavior over $0\text{--}6\text{ ms}$. Observed Python timings include a $2.42\text{ ms}$ GC tail spike in an earlier run and do not constitute a hard-real-time guarantee. Stronger variable-inertia baselines, supervisory handling for $B_{\mathrm{eff}}\not\succeq 0$, reference blending, and physical hardware validation remain necessary before deployment. Source code and a live demo are available at \url{https://huggingface.co/spaces/shun1968/cobot-admittance-embodied}.

\bibliographystyle{unsrtnat}
{\renewcommand{\bibfont}{\scriptsize}\setlength{\bibsep}{0pt}\bibliography{references_revised}}

\end{document}